# Locating a lunar rover by the elevation profile of its own drive: how much must the sky contribute?

Ahmet Ertuğrul Arık

Department of Information Systems and Technologies, Cappadocia University, Mustafapaşa, 50420 Ürgüp, Nevşehir, Türkiye

ORCID: 0000-0002-7952-4311 (https://orcid.org/0000-0002-7952-4311)

Corresponding author: Ahmet Ertuğrul Arık, ertugrul.arik@kapadokya.edu.tr

## Abstract

A lunar rover that has lost its position can match the elevation profile of its own drive to an orbital map, but a short drive is ambiguous within a wide region. This study asks how much the sky must contribute. An image of Earth and a tilt sensor give a heading reference, the altitude of Earth, which leaves a band about 7 km wide, and the rotation of its lit disk, which shortens the band to a strip. On 59 satellite images with 3-95% of the disk lit the median rotation error was 0.45°, against 0.56° with synthetic clouds. In simulated drives whose search area held the rover, the distance needed to find 90% of the positions within 500 m grew by 0.7-0.8 km per tenfold increase in area; the altitude shortened it by 1.4 km, a known heading by 1.0-2.8 km. With these image errors, profiles from LROC NAC terrain models at 32 sites were searched in the SLDEM2015 map. On highlands, 49% of positions were found after 2 km with the heading alone, 81% with the altitude as well and 89% when the rotation was used as a probability; after 5 km at least 95%. On maria the rates were 8%, 24% and 35% after 2 km, 56-77% after 5 km and 83-91% after 10 km. Success followed the ratio of relief to map error. The rover was simulated; on maria much depends on how well it measures slope and distance.

## 1. Introduction

A lunar rover cannot yet count on a satellite service to tell it where it is. Moonlight, the programme of the European Space Agency, aims at initial operations by the end of 2028 and full operations by 2030 (ESA, 2024). Studies expect positions to 5-10 m once four such satellites are combined with an elevation model (Audet et al., 2024; Melman et al., 2022), and a single relay satellite could give a position from its Doppler shift within two orbits (Coimbra et al., 2025). Until then, and later whenever the signal is missing, a rover that has lost track of its position must recover it from what it can sense by itself.

The sky offers one independent fix. The direction of the local vertical among the stars gives latitude and longitude, an idea studied for the Apollo roving vehicle (Hung, 1970) and taken up again since (Thein et al., 2008; Alexander et al., 2024). With a star sensor accurate to 3 arcseconds and a precise accelerometer, Ning and Fang (2009) reported errors within 60 m in a hardware-in-the-loop simulation. The Sun alone, observed by a vehicle at rest, gave errors of 8.5 km in an experiment on Earth, equivalent to 2.3 km on the smaller Moon (Yang et al., 2014). Earth is another target. From most of the near side it never sets, and libration moves it by only 7-8° (Gorkavyi et al., 2023). Kuroda et al. (2003, 2004) combined the directions of the Sun and Earth with dead reckoning, Cui et al. (2007) computed the centroid of the Earth disk for the same purpose, and Pu et al. (2018) located the centre of a partly lit disk to 10-17 arcseconds in laboratory tests.

These rover studies use Earth as a direction only. Spacecraft have long used more. The symmetry axis of the lit part of a planet or moon gives the direction of the Sun, and together with the centre of the disk it fixes the attitude (Mortari, 1997; Park and Mortari, 2008; Modenini and Zannoni, 2021). Images of Earth have served small satellites in a similar way (Sekiguchi et al., 2004; Kikuya et al., 2021), and from the boundary between day and night in images of a geostationary satellite Kühl (2005) obtained the rotation about the line of sight to about 7°. For a rover, the rotation of the disk against the local vertical would supply the second coordinate that a single direction cannot give. Whether that coordinate is worth having depends on what follows it.

The ground offers another fix, but it usually needs a starting guess. Rovers have been located by matching craters and rocks (Duran and Leloglu, 2026), local maps and orthoimages (Geromichalos et al., 2020; Fieschi et al., 2026) or the skyline (Cozman et al., 2000; Tian et al., 2024) to orbital data. The image-based methods of Fieschi et al. (2026) were tested with initial errors of up to 20 m, and Duran and Leloglu (2026) start from a known point. Others correct the odometry of a rover with orbital terrain as it drives (Nefian et al., 2014; Dai et al., 2026). Matching over wide areas has relied on panoramas of the horizon (Cozman et al., 2000), with errors of 180-360 m in an area of 1600 $km^2$ of the Atacama Desert (Bapna et al., 1998), or on lidar scans, with errors of no more than 100 m where a scan held enough topographic features (Carle et al., 2010). The Perseverance rover on Mars now locates itself on board against an orbital map to better than a metre (Verma et al., 2024). A survey of navigation methods for the lunar surface notes that matching a local elevation model to a global one becomes much harder without an initial guess (McKee, 2025).

A simpler signal has been used on Earth. A vehicle that stays on the ground records the elevation profile of its own track, and this profile can be matched to a map in the way cruise missiles have long done from the air (Golden, 1980). In aircraft, too, the length of the profile and the uniqueness of the terrain decide whether a fix can be trusted (Yun and Park, 2014). Simulations (Sonmez and Bingol, 2008) and field tests (Michiels et al., 2022; Vesely et al., 2022) have shown this for land vehicles. On roads, the recorded pitch of a vehicle has been matched to a network of 6000 km without a starting guess, with a success that grew with the length of the record (Vemulapalli et al., 2011). The method needs distance, tilt and heading. Images may serve to measure the distance, but nothing seen along the way has to be recognised in an orbital image. A search of OpenAlex, Scopus and Web of Science in December 2026 found no planetary rover that is located over a wide area by such a profile alone.

What has not been measured is how the two fixes trade against each other. A celestial position that is wrong by ten kilometres is of little use to a rover, and a short profile is ambiguous when a whole region must be searched. Together they may suffice, but how good does the celestial part have to be? This paper asks three questions. How much does each piece of celestial information contribute, from a reference for the heading to the altitude of Earth, the rotation of its disk, the Sun and the stars? How does the drive needed for a reliable match depend on the area that is left? Do the answers hold with real images of Earth and real terrain? The rover itself is simulated throughout.

## 2. Data and methods

### *2.1. What an image of Earth leaves to search*

The altitude of Earth and the rotation of its disk carry different parts of the position (Fig. 1). Let $\theta$ be the angular distance of the rover from the sub-Earth point and $\varphi$ its bearing as seen from that point. With the zenith angle $z$ of Earth, the lunar radius $R$ = 1737.4 km and the distance $D$ between the centres of the two bodies,

$$\theta = z - \arcsin\left(\frac{R}{D} \sin z\right) . \tag{1}$$

The second term is the parallax, at most 0.28° or 8.5 km on the ground. The altitude of Earth thus places the rover on a circle around the sub-Earth point, and the error of the vertical gives the circle its width: a tilt error of 0.05° corresponds to 1.5 km. The orientation of the disk in the sky, given by the axis of Earth and the boundary between day and night, is known for the date. The angle between this disk and the local vertical therefore changes one for one with $\varphi$, apart from the small effect of the parallax. An error of 1° in this rotation shifts the position by 21 km at $\theta = 45°$, and by less closer to the sub-Earth point, where the rotation loses its meaning. Altitude alone leaves a band to be searched. Altitude and rotation leave a strip, which is a piece of the same band.

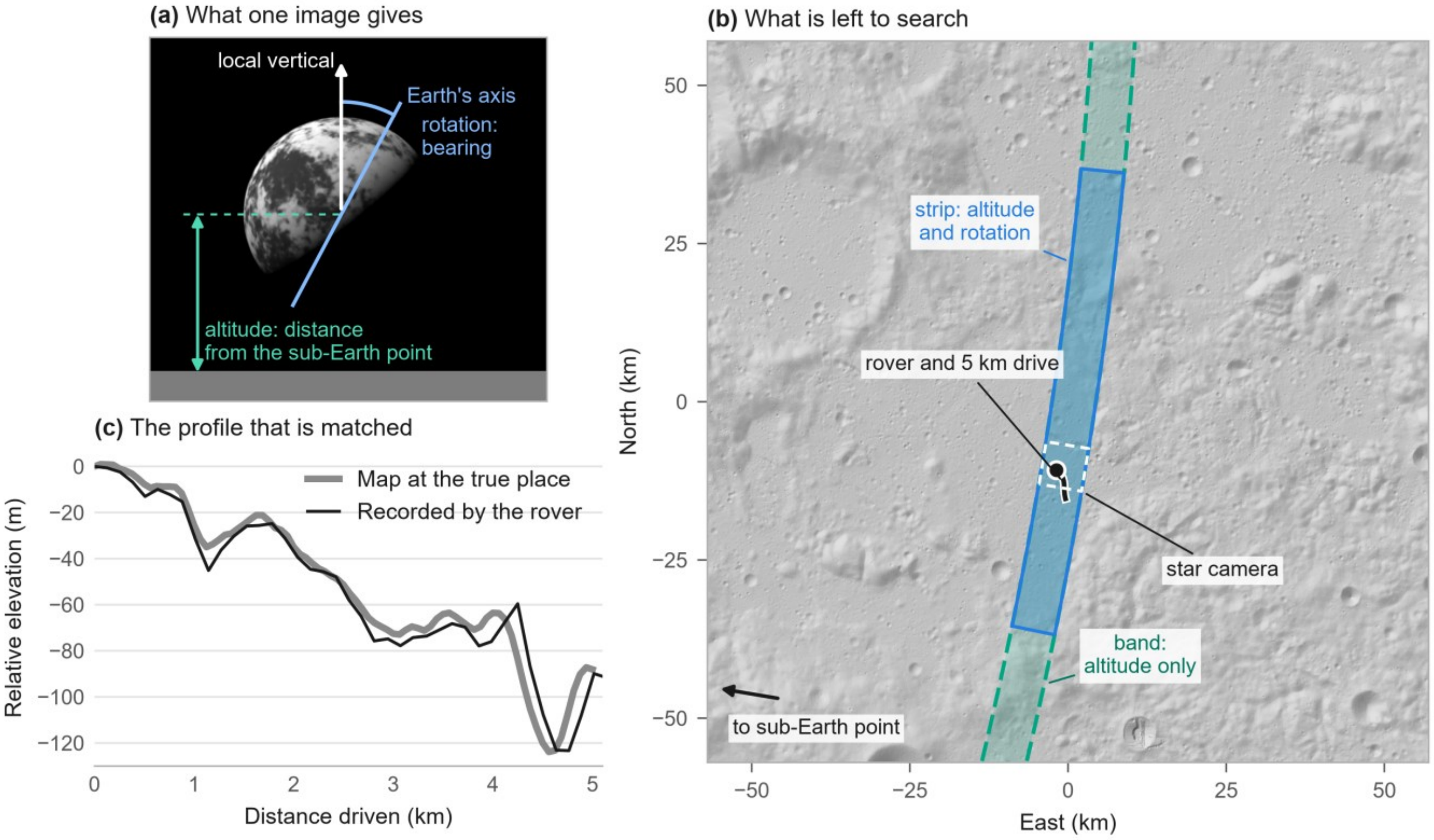

**Fig. 1.** From an image of Earth to a match with the map. The areas in (b) and the drive in (c) belong to one trial near the Apollo 16 site. The image in (a) is displayed with a gamma of 0.6.

The rotation is found by comparing the image with a cloud-free rendering of Earth for the same date. The rendering uses the DE421 ephemeris (Folkner et al., 2009) read with Skyfield (Rhodes, 2019), the orientation series of the Moon recommended by the International Astronomical Union (Archinal et al., 2018) and the Blue Marble map of surface reflectance (Stöckli et al., 2005) under a uniform veil of cloud. Image and rendering are passed through the function $\tanh(I/0.01)$, where $I$ is the reflectance times the cosine of the solar zenith angle. This stresses the boundary between day and night, which carries most of the match, and suppresses the contrast of clouds. A coarse search over all rotations in steps of 4° is followed by a fine search for the highest normalised correlation, and the disk centre is found by translation with an enhanced correlation coefficient (Evangelidis and Psarakis, 2008). The two steps alternate. The first rendering is made for the sub-Earth point and the second for the position found from the first, so the true position is never used. When more than 95% of the disk is lit the boundary almost vanishes, and the square root of $I$ is used instead so that the continents carry the match. The phase is known from the clock, so this switch needs no hidden information. The settings were chosen on 160 simulated development cases; all results come from other cases.

Synthetic images allowed many places and dates to be tested. For each of 300 cases the place was drawn uniformly by area from the part of the Moon where Earth stands at least 5° above the horizon, the date from 2027 to 2032, and Earth had to be at least 3% lit. Clouds were generated from three-dimensional noise with a power-law spectrum. The images were rotated and shifted at random, blurred, given noise of 1% of the bright level and stored in 8 bits. Three cameras showed Earth 30, 90 and 390 pixels wide. For comparison, a 16° camera with 1024 pixels across, similar to the cameras with which the Mars Exploration Rovers observe the Sun (Ali et al., 2005), would show it about 120 pixels wide. The 90-pixel camera is used in all later steps.

Clouds are the part that the simulation has to invent, so the rotation was also measured on real images. In 2021, 40 full-disk images in the 0.47 µm band were taken at random times from each of three geostationary satellites, GOES-16 and GOES-17 (Schmit et al., 2017) and Himawari-8 (Bessho et al., 2016). They were reduced to the same three disk widths, rotated, shifted and given the same noise. Coastlines agreed with the map to 1-2 km, and the images themselves were rotated by no more than 0.02°. The first 12 images of each satellite served for development and the other 84 for the test; nothing in the matching was changed. Two features of the satellites had to be modelled. The imagers scan Earth from north to south in about 9.5 minutes, during which the boundary between day and night moves by 2.4° and comes out tilted by about 1°. The rendering therefore used the position of the Sun at the scan time of each row, which a camera on the Moon would not need. And since the satellites are only 42,164 km from the centre of Earth, the phase was expressed as the lit part of the visible disk, which ranged from 1% to 98%. Unless stated otherwise, results refer to ordinary phases, with 3-95% of the disk lit.

## *2.2. Matching the drive to the map*

The rover records distance, slope and changes of heading. For every 62.5 m of horizontal distance the slope along the track gives a step in height, and the steps are summed to a profile. The heading is needed to lay the track on the map. An observation of Earth gives its direction relative to the rover, and between such observations the rover keeps count of its turns. What this direction means on the map depends on the position, so the azimuth of Earth is computed anew for every place that is tried. Table 1 lists the errors given to the rover. The heading of each step carries one error that is constant over the drive and one that is drawn anew, as if the direction of Earth were renewed on the way; errors that build up when it is seen only once were tested separately. The values are assumptions, but the published ones beside them suggest that the distance error is realistic for a rover that measures its motion with images and too small for one that relies on its wheels. The constant part of the heading error is increased by the effect of tilt on the azimuth of Earth. Tracks curve at random, with a wander of 30° over about 3 km, and avoid slopes steeper than 15° over 62.5 m.

**Table 1.** Errors assumed for the rover (one standard deviation) and published values.

| Quantity | Constant over the drive | Random, per 62.5 m | Published values |
| --- | --- | --- | --- |
| Distance | 2% | 5% | 1-4% with image matching, up to 15% with wheels and inertial unit (Wan et al., 2014); 2% (Maimone et al., 2007) |
| Heading relative to Earth | 0.2° | 1° | 0.11° from the Sun, at rest (Yang et al., 2014); 0.5° allowed on Mars rovers (Ali et al., 2005) |
| Tilt while driving | 0.05° | 0.1° | none found |
| Tilt while viewing Earth, per axis | 0.05° | - | 0.02°, at rest (Yang et al., 2014) |

The search lays the track on the map from every candidate starting point, 118 m apart, and compares the elevations $h$ along it with the recorded profile $m$ every 125 m. The 100 best local minima are then refined in position, distance scale $k$, heading error $\psi$, offset $c$ and trend $b$, by minimising

$$J = \sum_i \left( \frac{h_i - k\, m_i - c - b(s_i - \bar{s})}{\sigma} \right)^2 + \left( \frac{k - 1}{\sigma_k} \right)^2 + \left( \frac{\psi}{\sigma_\psi} \right)^2 + \left( \frac{b}{\sigma_b} \right)^2 , \tag{2}$$

where $s$ is the distance along the track, $\bar{s}$ its mean over the $n$ points compared, $\sigma$ = 3.2 m the expected difference between map and measurement, and $\sigma_k$, $\sigma_\psi$ and $\sigma_b$ are the constant errors of Table 1 in distance, heading and tilt while driving, the last two in radians. The elevations $h_i$ depend on the position, on $k$ and on $\psi$, which stretch and turn the track. The recorded profile is multiplied by $k$ because its steps are slopes times the measured distance. A result counts as correct when the end of the drive is found within 500 m. The limit is not critical: in the final test, doubling it to 1 km would change 0.5% of the results from 5 km onwards. Appendix A gives the details.

The strip was sized to contain the rover in about 95% of cases. The band has the same width but no ends, so it should contain the rover in 97.5%. The half-width towards Earth is 3.4 km, the 97.5th percentile of the tilt error. The half-length of the strip follows from the 97.5th percentile of the simulated rotation errors, 3.2°, together with the tilt error. This percentile comes from the same synthetic images whose errors are reported below, so only the satellite images test it independently. A square of 300 km by 300 km, placed at random around the rover but inside the map tile, stands for the case without a position fix, in which Earth gives the heading and nothing else. The band is the part of this square that agrees with the altitude of Earth. Band or strip is searched first. If its best fit is no worse than 95% of the fits that true positions gave in development drives, it is accepted. Otherwise the whole square is searched as well, and its best place is preferred only if it fits better by a margin that reflects the prior probability per unit area of the two regions.

Band and strip treat all places inside them alike, although small errors of the altitude and the rotation are more likely than large ones. The same observations were therefore also used as probabilities. All places in the square within 3.5 standard deviations of the measured altitude were searched once, and $-2 \ln$ of the probability density of the observations was added to $J$. The altitude had a normal distribution, and the rotation a Student distribution fitted to the errors of the same synthetic images (2.4 degrees of freedom, scale 0.73°), whose long tails allow for mismatches.

Gravity does not point exactly to the centre of the Moon. Dense bodies draw the vertical aside, and according to Alexander et al. (2024) ignoring this can shift a celestial position by 5 km. The celestial methods of Ning and Fang (2009) and Yang et al. (2014) do not mention the effect; Taylor (2025) includes it by combining a star tracker with a gravity model. Here the deflection was computed at the actual surface from the gravity model GRGM660PRIM (Lemoine et al., 2013) up to degree 420, beyond which its agreement with the terrain declines. The model refers to the principal axes of the Moon and the map to the mean-Earth axes, which differ by about 0.9 km on the ground; the two were brought together. The deflection enters in four places: the altitude of Earth, the rotation of the disk, the heading, and the profile, which refers to a level surface and not to a sphere. A rover that carries the model can correct all four at every candidate position. What the model cannot resolve was estimated from the attraction of the terrain itself, with a crustal density of 2550 kg $m^{-3}$ (Wieczorek et al., 2013), and was left uncorrected. Gravity was kept out of the main tests and introduced in a repetition of the last one, so that its effect can be seen separately.

### *2.3. Tests*

The map is SLDEM2015 (Barker et al., 2016), with 512 pixels per degree or 59 m in latitude, in the two tiles between 30° S and 30° N and between 0° and 45° E. Its error was estimated from stereo models of the LROC Narrow Angle Camera, NAC (Robinson et al., 2010; Henriksen et al., 2017), in windows of 4 km at 18 places, none of which is a test site. After alignment the standard deviation of the difference had a median of 2.8 m, and its correlation fell to one half over 89 m. Map error with these properties was added wherever the terrain was simulated from the map, which was done in the southern tile only.

To measure the effect of the search area, one set of drives was searched in areas of different size. In each of two terrains, the interior of Mare Nectaris and the highlands west of it, 200 drives of 0.5-20 km were matched eight times with the same errors. Four areas came from the sky: the band, the strip, a strip in which the direction of the Sun, known to 0.1°, replaces the rotation of the disk, and the small patch left by a star camera limited only by the tilt error. Four were squares of 10-300 km that always contain the rover. The drive needed is the length at which 90% of the positions are correct when the area contains the rover, interpolated on a logarithmic scale between the lengths tested. The heading is known equally well in all these cases. To see what this knowledge is worth, the squares of 10, 30 and 100 km were searched again for a rover that does not know its heading. All directions were tried at every starting point in steps of 2°, and the refinement left the heading free. The largest square was searched in this way for 100 drives in each terrain; the square of 300 km would have taken too long.

At 32 sites the rover drove on one terrain model and searched another. The elevations under its track came from a NAC model and the search used SLDEM2015, so the difference between two independently processed products takes the place of a simulated error. The two are not fully independent, because NAC models are tied to the laser altimeter data that SLDEM2015 also contains. Twenty-four sites lie on mare and eight on highlands (Table B.1). The first ten, two of them on mare, are in the southern tile. Two sites say little about maria, so 22 mare sites in the adjoining tile were added after the first ten had been analysed, with no change to the method. They were chosen by a rule fixed before any of them was searched: every NAC model labelled as mare on which at least 20 of 4000 random tracks of 10 km were passable, and of models less than 60 km apart only the largest. Each site received 30 drives of 10 km, evaluated after 1, 2, 5 and 10 km, and the 26 sites with long passable tracks another 20 drives of 20 km, 1,480 in all. No drive was removed because the map was poor. Only 0.4% of the area of the strips lay outside the two tiles and could not be searched.

The last test joins the satellite images to this terrain. Each of these drives was given the errors that had been measured on one of the 59 images at ordinary phases, and the date of that image for the libration. This transfers the errors of the image matching to the Moon; it does not reproduce the view that a rover would have had on that date. The areas kept the sizes derived from simulation. The searches that start with the strip were then repeated with gravity. The search of the strip alone was repeated with changed vehicle errors while all other random draws stayed fixed. The strip was widened with the error of the tilt while viewing Earth, but the search was not told that the other errors had changed.

Results for mare and highlands are given separately. In contrast to Table 3, they count every drive, including those whose search area missed the rover. Differences between searches on the same drives have 95% intervals from resampling the sites and the satellite images together, each with its own multiplicity, since drives share both. The bars in the figures come from resampling sites and then drives. Intervals for the simulated drives come from resampling drives, and those for the rotation from resampling images, each with all its synthetic counterparts. No random seed used in development was used in a test.

All computations and figures were made with Python scripts, written and run with the large language model Claude Opus 5.6 (Anthropic) in the Claude Code application under the direction of the author. The model was not a source of data: the numbers come from the images, maps, terrain models and ephemerides named above, and the scripts can be run again without it.

## 3. Results

The altitude of Earth is known well, its rotation less so. In the 256 simulated cases with less than 95% of the disk lit, the 90-pixel camera and the tilt error of 0.05° gave a median position error of 13.5 km. Towards Earth 95% of the errors lay within 3.1 km, almost all of it due to tilt; across, 95% lay within 58.7 km. With 390 pixels the median fell to 7.1 km. With 30 pixels it rose to 26.9 km, and 8% of the images were matched with a rotation wrong by more than 10°. The best phases were those with a quarter to 60% of the disk lit. Without clouds and noise the median rotation error was only 0.03° at 90 pixels. When the direction of the Sun replaced the rotation, the median error fell from 13.7 to 2.9 km in the 120 cases with the Sun at least 5° above the horizon and well separated from Earth.

In the median, real clouds were no harder than synthetic ones (Fig. 2, Table 2), although the largest errors were not smaller. At 90 pixels the rotation error was 0.45° on satellite images and 0.56° with synthetic clouds in the same views, a ratio of 0.81 (0.57-1.01). At 90 and 390 pixels the synthetic clouds seen from the satellites and from the Moon gave almost the same distribution; at 30 pixels gross errors were more frequent from the Moon. On the real images the centre of the disk was displaced from the Sun by 0.4 pixels, possibly by twilight, which the rendering lacks. This corresponds to about 0.3 km on the Moon and is small against the 1.5 km of the tilt error. On Artemis I, too, images of Earth were less accurate than predicted until the assumed bias of the atmosphere was readjusted (Inman et al., 2024).

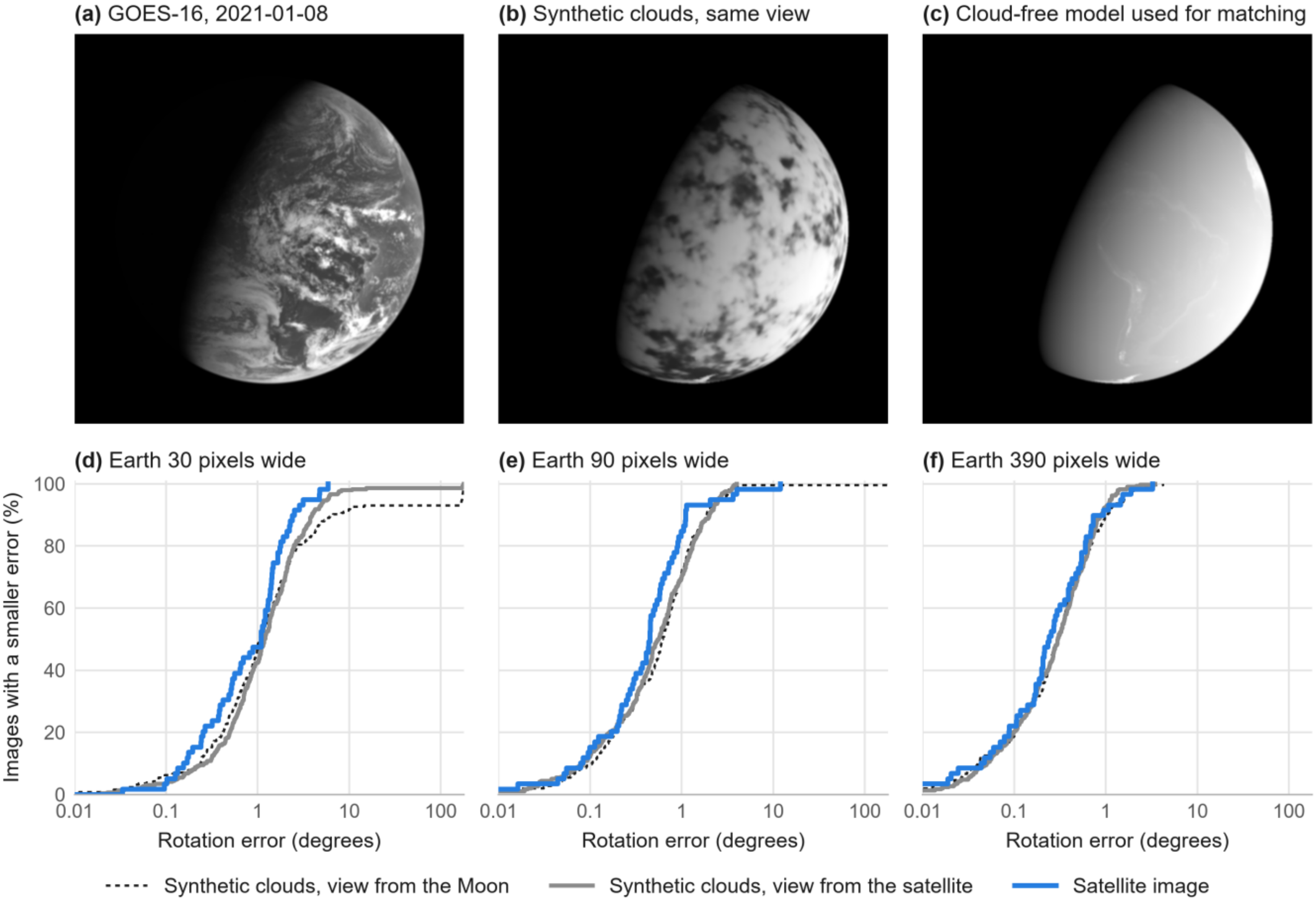

**Fig. 2.** Images of Earth and the errors of the rotation found in them, at ordinary phases. The images are displayed with a gamma of 0.6. Satellite image: NOAA.

**Table 2.** Error of the rotation of the disk on 59 satellite images at ordinary phases, with five sets of synthetic clouds for each view.

| Disk | Clouds | Median (°) | 90th percentile (°) | 97.5th percentile (°) | Above 10° | Nearly full Earth: median (°) | Nearly full Earth: above 10° |
| --- | --- | --- | --- | --- | --- | --- | --- |
| 30 pixels | Satellite | 1.10 (0.53-1.31) | 2.43 (1.76-4.75) | 4.76 (2.46-5.89) | 0% | 1.97 | 0% |
| 30 pixels | Synthetic | 1.19 (1.00-1.39) | 3.94 (3.20-5.14) | 7.72 (5.15-117) | 2% | 8.36 | 41% |
| 90 pixels | Satellite | 0.45 (0.32-0.57) | 1.10 (0.89-3.66) | 3.85 (1.10-12.04) | 2% | 2.60 | 0% |
| 90 pixels | Synthetic | 0.56 (0.47-0.66) | 2.01 (1.60-2.26) | 2.95 (2.50-3.60) | 0% | 5.77 | 31% |
| 390 pixels | Satellite | 0.24 (0.20-0.36) | 0.77 (0.60-1.53) | 1.73 (0.85-3.26) | 0% | 1.31 | 0% |
| 390 pixels | Synthetic | 0.30 (0.26-0.36) | 0.89 (0.75-1.08) | 1.35 (1.14-1.71) | 0% | 4.55 | 20% |

Brackets give 95% intervals. The last two columns refer to 16 images with 95-98% of the disk lit.

The rotation has two weak points. When Earth is nearly full, the boundary between day and night disappears and the median error at 90 pixels rises to 2.6°. None of the 16 satellite images in this group was wrong by more than 10°, against 31% of the synthetic ones, but one of three such images in the development set was, and phases above 98% did not occur. At the opposite end, the nine test images with less than 3% of the disk lit gave a median error of 1.5°, against 1.3° with synthetic clouds. The other weakness is a rare mismatch. One thin crescent, 8% lit, gave an error of 12.0°, whereas 24 repetitions of the same image with other rotations and noise stayed within 4.3°, so the clouds alone do not explain it. One such case in 59 images is compatible with a true rate anywhere between 0.04% and 9%.

The drive that a rover needs grows with the logarithm of the search area (Fig. 3, Table 3). For squares, each tenfold increase in area lengthened the drive by 0.77 km (0.57-1.10) in mare and by 0.70 km (0.63-0.79) in highland terrain. The long areas left by the sky needed nearly the same drive as squares of equal size, within 0.1 km in mare and 0.3 km in the highlands, so size explains most of the effect. A logarithm is to be expected if the risk of a false position falls exponentially with the number of measurements, as Nygren (2005) showed for underwater vehicles. The terrain matters more than the area. For the same area the smooth mare required about twice the drive of the highlands.

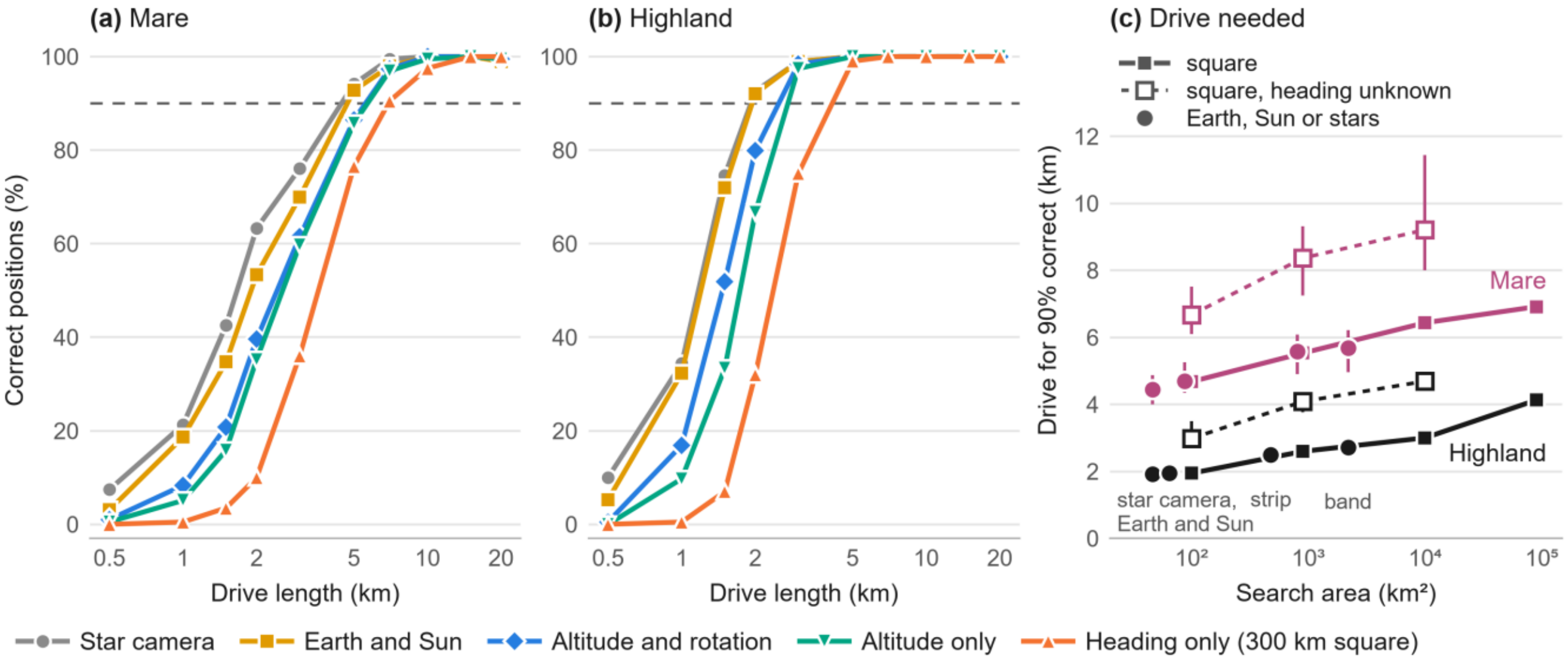

**Fig. 3.** Effect of the search area in simulated drives. The dashed line marks 90%. Bars in (c) are 95% intervals; those of the filled squares are in Table 3.

**Table 3.** Search area, error of the celestial fix alone, and drive needed for 90% correct positions. The heading is known unless stated otherwise.

| Search area | Area, mare ($km^2$) | Area, highland ($km^2$) | Error before driving, mare (km) | Error before driving, highland (km) | Drive needed, mare (km) | Drive needed, highland (km) |
| --- | --- | --- | --- | --- | --- | --- |
| Star camera | 46 | 46 | 1.8 | 1.8 | 4.4 (4.0-4.9) | 1.9 (1.8-2.1) |
| Earth and Sun | 87 | 64 | 2.5 | 2.2 | 4.7 (4.3-5.3) | 1.9 (1.8-2.2) |
| Earth, altitude and rotation (strip) | 809 | 478 | 9.0 | 6.1 | 5.6 (4.9-6.1) | 2.5 (2.3-2.6) |
| Earth, altitude only (band) | 2,189 | 2,188 | - | - | 5.7 (5.0-6.2) | 2.7 (2.6-2.8) |
| Square, 10 km | 100 | 100 | - | - | 4.7 (4.3-5.1) | 1.9 (1.9-2.1) |
| Square, 30 km | 900 | 900 | - | - | 5.5 (4.8-6.1) | 2.6 (2.4-2.7) |
| Square, 100 km | 10,000 | 10,000 | - | - | 6.4 (5.9-7.0) | 3.0 (2.9-3.5) |
| Square, 300 km (heading only) | 90,000 | 90,000 | - | - | 6.9 (6.3-7.9) | 4.1 (3.9-4.3) |
| Square, 10 km, heading unknown | 100 | 100 | - | - | 6.7 (6.1-7.5) | 3.0 (2.9-3.5) |
| Square, 30 km, heading unknown | 900 | 900 | - | - | 8.4 (7.3-9.3) | 4.1 (3.8-4.3) |
| Square, 100 km, heading unknown | 10,000 | 10,000 | - | - | 9.2 (8.0-11.4) | 4.7 (4.5-4.9) |

200 drives in each terrain, 100 in the last row; areas and errors are medians. Each row uses the drives whose area contains the rover, whereas the differences in the text use the drives for which all areas do. Brackets give 95% intervals.

A reference for the heading matters as much as a fix of the position. When the heading was unknown, the drive needed in squares of 10, 30 and 100 km grew by 2.0 km (1.5-2.8), 2.8 km (1.9-3.7) and 2.8 km (1.7-4.9) in mare and by 1.0 km (0.9-1.5), 1.5 km (1.2-1.7) and 1.8 km (1.3-2.0) in the highlands. Even within a square of 100 km a drive of 9.2 km was then needed in mare. If the logarithm holds beyond the areas tested, a rover that has no help from the sky at all would need about 11 km in mare and 6 km in the highlands to find itself within 300 km.

Of the position itself, the first and crudest piece of celestial information is worth the most, again because of the logarithm. The altitude of Earth alone shortened the drive by 1.4 km (0.9-2.3) in mare and by 1.4 km (1.2-1.6) in the highlands, compared with the square of 300 km. The rotation of the disk, which cuts the remaining area by another factor of three to five, added 0.2 km (0.0-0.4) and 0.2 km (0.1-0.4). A star camera would add a further 1.1 km (0.7-1.5) and 0.6 km (0.4-0.7) to altitude and rotation. The altitude alone thus brought about half of what the star camera brings in mare and three fifths of it in the highlands. Used as a probability, the rotation gained more, 0.4 km (0.0-0.7) and 0.4 km (0.2-0.6), and the star camera a further 1.1 km (0.6-1.7) and 0.5 km (0.3-0.7).

With satellite images and NAC terrain the order of the searches is the same, but maria need much longer drives (Fig. 4, Table 4). On highlands, the search of the square alone found 49% of the positions after 2 km, the search that starts with the band 81%, and the one that starts with the strip 83%. On maria the same searches found 8%, 24% and 29%. The band gained 32 points (23-42) on highlands and 16 points (11-21) on maria. Leaving out any single site kept this gain between 30 and 33 points on highlands and between 15 and 17 on maria. As a limit the rotation added 2 points (−5 to 9) and 5 points (1-9). As a probability it was worth more. The altitude used in this way did no better than the band up to 5 km, but altitude and rotation together found 89% and 35% after 2 km, 8 points (3-14) and 11 points (6-16) more than the altitude. A limit that is wide enough for the largest errors makes little use of the many small ones.

After 5 km the rates were 95-98% on highlands, where the rotation no longer mattered. On maria they were 56% for the square, 70% and 72% for the searches that start with the band and the strip, and 77% with both observations as probabilities, where the rotation still added 5 points (2-8). After 10 km the rates were at least 99% on highlands and 83-91% on maria. After 20 km the two-step search found 96% on maria and 100% on highlands. When every drive is counted, 90% success on highlands took 4.5 km (3.9-7.1) with the heading alone, 3.4 km (2.0-5.9) with the band and 2.2 km (1.8-4.8) with both observations as probabilities. On maria it took 9.6 km even with both observations, and the square alone did not reach it within 10 km. The simulated mare had been easier: there the two-step search found 86% after 5 km. Positions that were correct had a median error of 35-46 m, depending on the length.

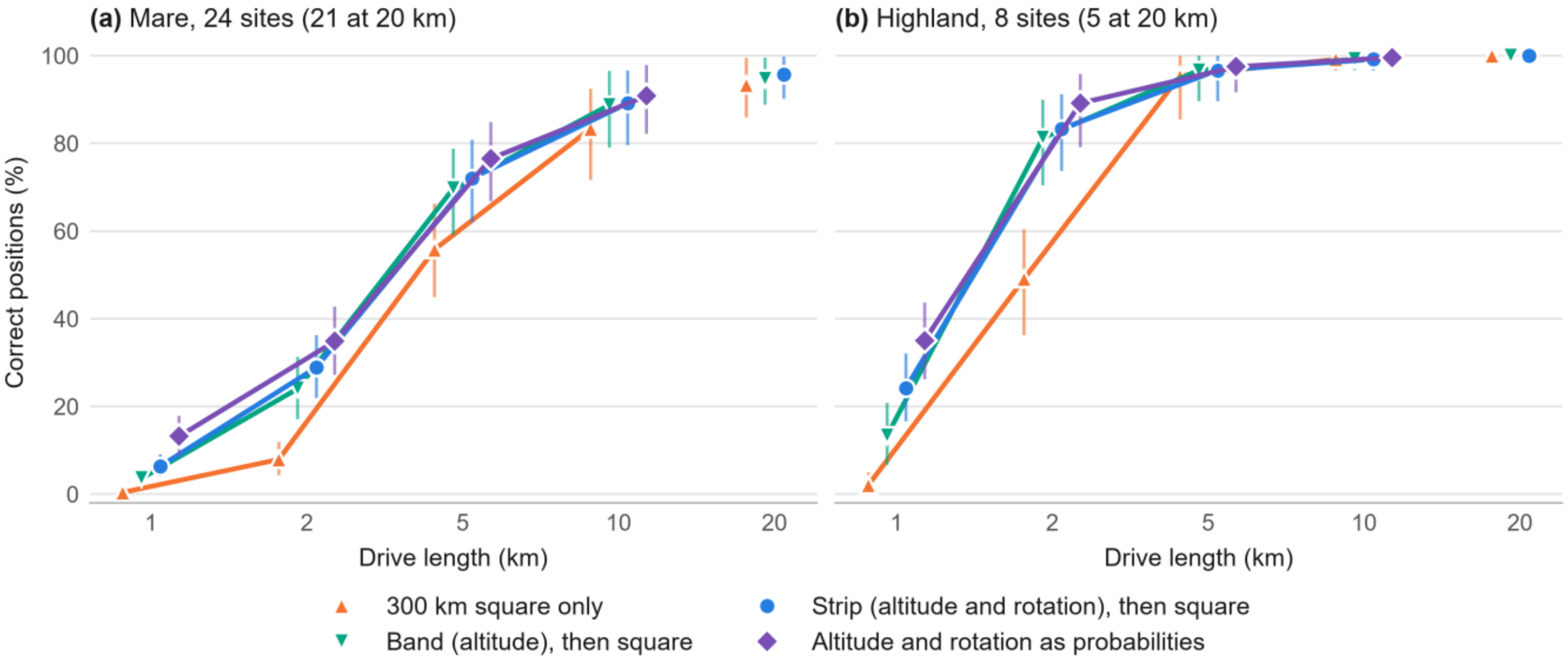

**Fig. 4.** Correct positions with errors from satellite images and terrain from NAC models. Bars are 95% intervals.

**Table 4.** Correct positions (%) on maria / highlands, with errors from satellite images and terrain from NAC models.

| Search | 1 km | 2 km | 5 km | 10 km | 20 km |
|---|---|---|---|---|---|
| 300 km square only | 0 / 2 | 8 / 49 | 56 / 95 | 83 / 99 | 93 / 100 |
| Band only | 4 / 13 | 24 / 81 | 70 / 96 | 89 / 99 | 94 / 100 |
| Strip only | 6 / 25 | 29 / 82 | 69 / 91 | 84 / 94 | 91 / 96 |
| Band, then square | 4 / 13 | 24 / 81 | 70 / 97 | 89 / 99 | 95 / 100 |
| Strip, then square | 6 / 24 | 29 / 83 | 72 / 97 | 89 / 99 | 96 / 100 |
| Altitude as probability | 5 / 16 | 24 / 81 | 72 / 98 | 91 / 99.6 | - |
| Altitude and rotation as probabilities | 13 / 35 | 35 / 89 | 77 / 98 | 91 / 99.6 | - |
| Strip, then square, with gravity, not corrected | 6 / 22 | 27 / 80 | 70 / 97 | 87 / 99 | 94 / 100 |
| Strip, then square, with gravity, corrected | 6 / 23 | 28 / 85 | 72 / 97 | 89 / 99 | 95 / 100 |
| Strip, then square, without visual odometry | 4 / 13 | 15 / 54 | 46 / 89 | 62 / 93 | - |

720 drives on 24 mare sites and 240 on eight highland sites; the drives of 20 km are others, 420 on mare and 100 on highlands. The heading relative to Earth is known in all rows. Without visual odometry, the errors are 10% in distance, with a further 25% drawn anew every 62.5 m, 0.5° in heading and 0.1° in tilt while driving. Drives of 20 km were not repeated for the rows with a dash.

What separates the sites is their relief, measured in units of the map error (Fig. 5b, Table B.1). The relief is taken here as the standard deviation of the map elevation along 5 km of drive after removal of a straight line, and the map error as the standard deviation of the difference between the two elevation models along the drives. The relief was 3-22 m on maria and 25-37 m on highlands, while the map error was 2.8 m in the median. Success after 5 km rose with their ratio (rank correlation 0.91), from 17-63% at the four sites where the relief was less than 1.3 times the map error to 100% at the nine sites where it was more than five times as large. Three flat sites, at Lunokhod 2, at Cauchy and on a rille in Mare Serenitatis, account for 58 of the 78 failures on maria after 10 km. After 20 km 16 of the 18 failures that remained on maria were at the same three sites, which lost 16 of their 60 drives. The relief can be read from the map before a drive, so its length can be planned.

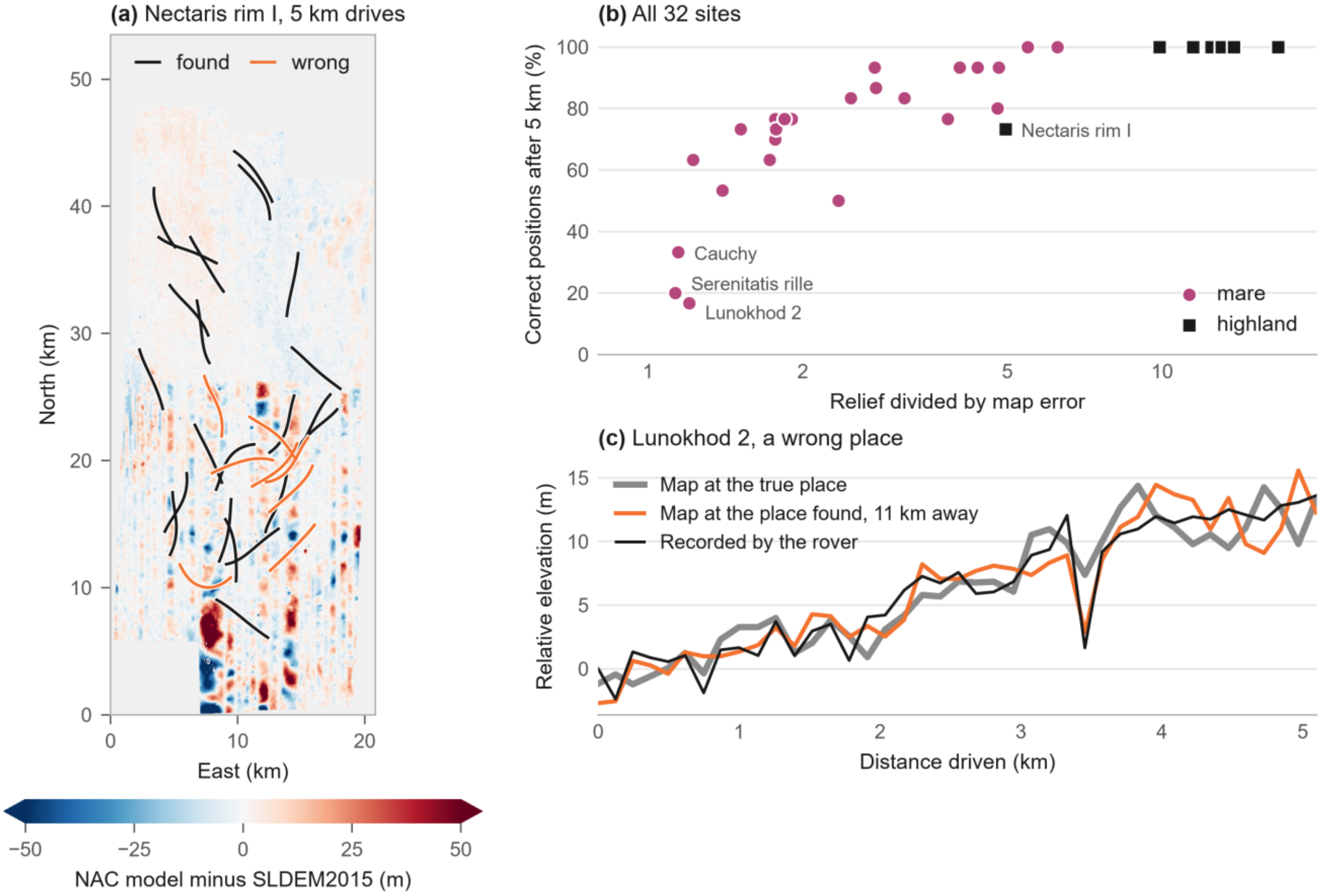

**Fig. 5.** (a) Difference of the two elevation models at one site, relative to its median, with drives of 5 km. (b) Success of the two-step search after 5 km at each site. (c) The failure with the median error at Lunokhod 2; offset and trend of the maps are fitted.

A limit also has a price. The rover was outside the strip in 115 of the 1,480 drives, or 7.8%, where 5% was intended. The band missed it in 43, or 2.9%, where 2.5% was intended. For this reason the strip alone found fewer positions after 5 and 10 km than the band alone. The wider search repairs most of this where the terrain is distinct. All 21 highland drives of up to 10 km that began outside the strip were located after 5 km, 6 of them by the search of the strip itself, because the rover was just beyond its edge. On maria 25 of 52 were located after 5 km and 43 after 10 km. The wider search can also do harm: it replaced a correct place in the strip by a wrong one in 4 drives after 5 km and in 3 after 10 km. On balance the two-step search was better than the strip alone from 5 km onwards, and it was faster than the square alone. For drives of 5 km it took 0.9 s on average with the strip and 0.6 s with the band, on one processor core, against 6.5 s.

Correcting for gravity removes a shift of up to 5 km (Fig. 6). Within the two tiles the deflection moves the apparent position by 0.8-0.9 km in the median and by 5.1 km at most. The shift is largest around Mare Nectaris and Mare Serenitatis, whose dense interiors draw the vertical inwards and so push the apparent position outwards, and along the rims of large craters. The fine north-south lines in Fig. 6 are noise of the gravity model. The effect of the shift on the search was smaller than these numbers suggest, because the area is already 3.4 km wide on either side, and only the part of the shift that points towards Earth moves the rover out of it. Uncorrected, it lowered the share of strips that contain the rover from 92.2% to 88.6%; with the correction it was 92.4%. It lowered the correct positions after 2 km from 83% to 80% on highlands and from 29% to 27% on maria. The average hides five sites with larger shifts, where the share fell to 68-80%, from 90-96% with the correction. The part that the model cannot resolve amounts to 0.16 km in the median and 2.2 km at most. It could be reduced by computing the attraction of the terrain on board, which was not done here.

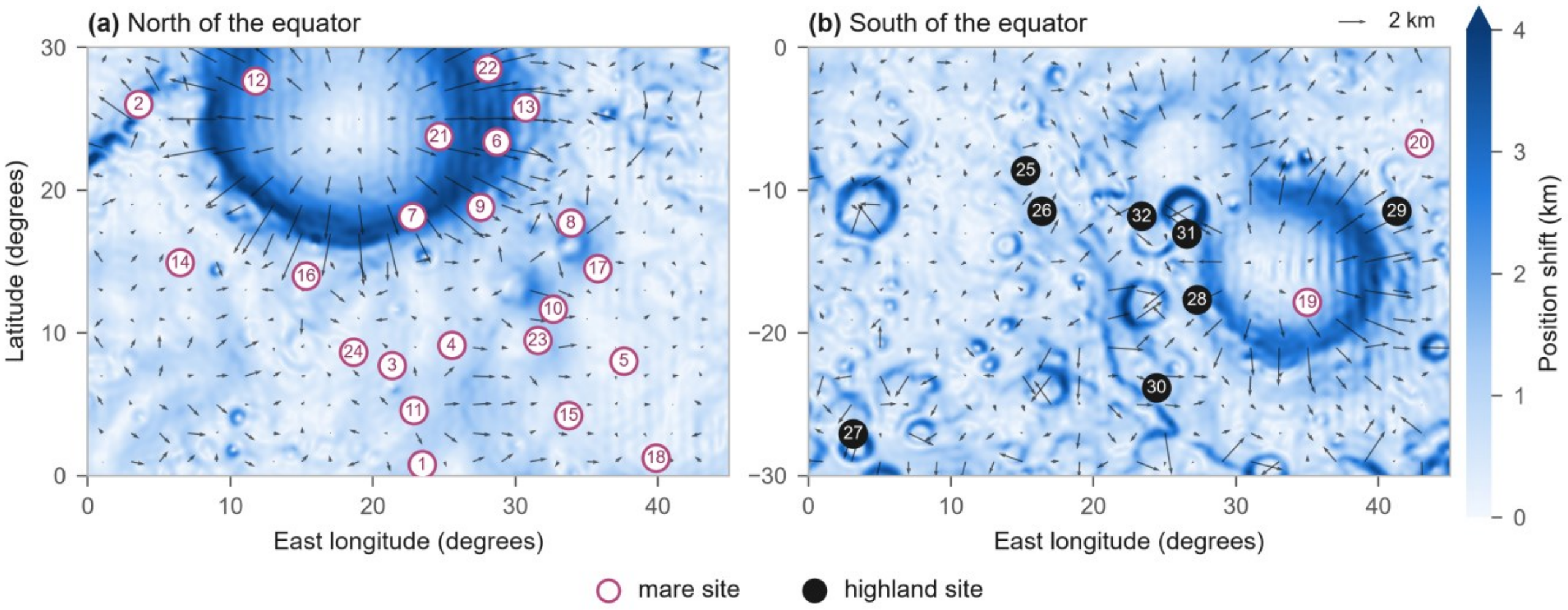

**Fig. 6.** Shift of the apparent position caused by gravity, and the 32 sites, numbered as in Table B.1.

On highlands distance is the vehicle error that matters most; on maria the slope measured while driving matters as much (Fig. 7). When the distance error was multiplied by five, to 10%, it lowered the success of the strip search after 5 km from 91% to 88% on highlands and from 69% to 49% on maria. The same factor in heading cost 0 and 3 points and tilt while driving 1 and 20 points. The tilt with which Earth is viewed matters for short drives, since it sets the width of the area: without this error, success after 1 km would rise from 25% to 46% on highlands and from 6% to 18% on maria. A rover without visual odometry, with the errors given in Table 4, reached 89% on highlands and 46% on maria after 5 km, and 93% and 62% after 10 km. Part of this loss belongs to the search. With the distance error alone multiplied by five, 230 of the drives of 10 km were not found although the strip contained them, and in 68 of these the true place fitted better than the chosen one once the scale of the distance was searched as well.

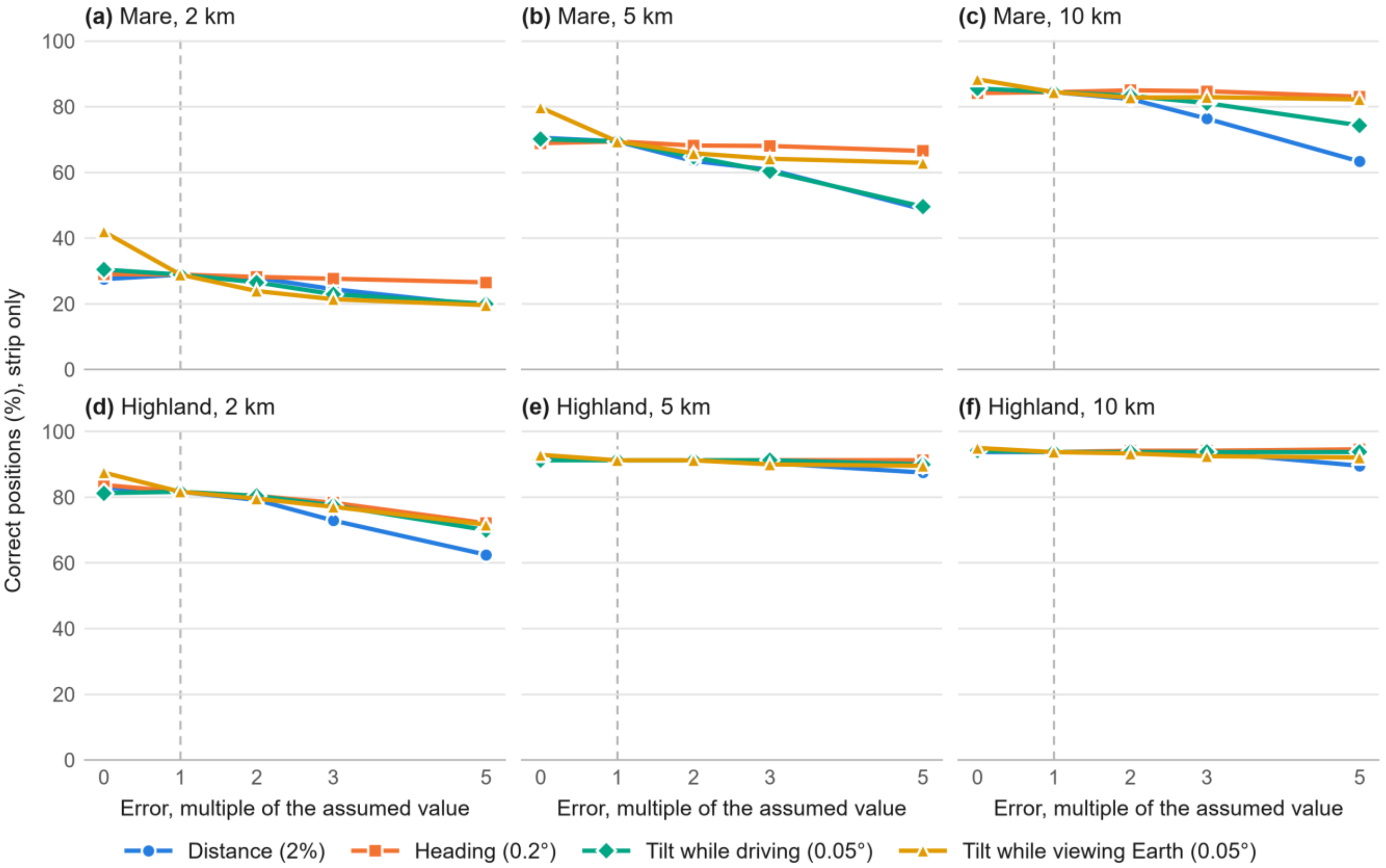

**Fig. 7.** Effect of one vehicle error at a time; both parts of the error in Table 1 are multiplied. The legend gives the assumed constant part.

Errors that vary slowly along the track are harder to average out than those of Table 1, so several were added on top of them. If Earth is seen only once, errors in the counted turns build up. A random walk of the heading that reached 3° after 5 km cost the strip search 0 and 4 points on highlands and maria after 5 km and 4 and 12 points after 10 km. One of 5° cost 5 and 8 points and 20 and 28 points. A drive of 10 km therefore calls for a new look at Earth on the way. The slope is the more delicate quantity, because a chassis that sinks unevenly or stands on stones does not show the slope of the ground. A slope error of 0.5° that stays correlated over 500 m lowered the success after 5 km from 91% to 88% on highlands and from 69% to 35% on maria, and one of 1° to 70% and 13%. Even at 0.3° it cost 1 and 23 points. A constant slope error of 0.5° cost 4 and 30 points. Patches of slip, with a distance error of 10% correlated over 500 m, cost 1 and 7 points and at 20% 11 and 24 points. Slip of 2% per degree of slope, uphill only, cost 13 and 3 points after 2 km and 0 and 3 points after 5 km.

The failures have different causes on the two terrains. On highlands all eight failures after 5 km and both after 10 km belong to one site on the rim of Nectaris, where the two elevation models disagree (Fig. 5a). The disagreement begins at 17.0° S, and south of this line the standard deviation of the difference rises from 2.9 to 8.4 m. SLDEM2015 was assembled from stereo models that each cover 1° by 1° (Barker et al., 2016). The elevations of SLDEM2015 change their roughness across this line, from 1.3 to 1.1 m, whereas those of the NAC model do not (2.9 m on both sides). The fault therefore lies in all probability in SLDEM2015. On maria the two models agree as well as elsewhere, but on flat ground a wrong place fits as well as the true one. In the failure with the median error at Lunokhod 2 (Fig. 5c), the map 11.4 km from the true position follows the recorded profile more closely than the map at the true one, with a cost $J$ of 9.6 against 14.9. In the simulated mare, doubling the error of the map alone lowered the success of the strip search after 5 km from 84% to 46%, whereas doubling the error in distance, tilt or heading left it between 78% and 82%.

A rover should know when not to trust its result. A poor fit reveals a faulty map. The wrong places there lay 28-256 km from the true ones, but in all ten cases even the best fit exceeded the limit that triggers the wider search. This test does not help on maria, where 195 of the 201 failures after 5 km fitted well, and it also sets aside 8% of the correct positions after 5 km and 11% after 10 km. A better sign is the margin between the best place and the best one more than 500 m away from it. Where this margin in $J$ exceeded 10, 385 of 390 positions on maria and 232 of 237 on highlands were correct after 5 km, and 618 of 627 and 238 of 240 after 10 km. On maria 54% of the drives reached the margin after 5 km and 87% after 10 km. A rover could thus drive on until the margin is reached. This use of the margin was devised after the results were known, so it needs confirmation on other drives.

## 4. Discussion

The first pieces of information from the sky are worth the most, because the terrain does the fine work and the cost of a larger area grows only with its logarithm. The very first is a direction. Without it every starting point has to be tried in all directions, and the drive becomes 1.0-2.8 km longer. The second is the altitude of Earth, which removed 98% of the square and, in the simulated drives, brought at least half of what a star camera brings. Everything added after it, from the rotation of the disk to the stars, shortened the drive by smaller steps. The size of the steps depends on what is known beforehand. If nothing were known, the altitude would leave a full circle around the sub-Earth point, about 43,000 $km^2$ at $\theta = 35°$, and the relation of Fig. 3c suggests that the rotation would then save about 1.3 km. If the position were already known to a few tens of kilometres, the strip would be longer than the region in question and the rotation would add nothing.

How the information is used matters as well. As a limit the rotation gained no more than 5 points after 2 km. As a probability it gained 8 points on highlands and 11 on maria, and on maria it still helped after 5 km. A rover with a camera pointed at Earth obtains the rotation from the same image, so there is little reason to discard it.

The terrain decides more than the sky. On highlands 95% of the positions were found after 5 km without any fix of the position, among the places in 90,000 $km^2$. This is not independence from the sky, because the heading came from Earth. On maria the fix was still worth several points after 10 km, and where the relief hardly exceeds the error of the map even a drive of 20 km may not suffice. The ratio of the two can be estimated from the map beforehand, and the margin to the second-best place tells the rover on the way whether to go on. The benefit of the fix is that a reliable position is available earlier, which matters for a slow rover that needs days for a few kilometres, and that the search becomes about seven times faster.

For a mission this argues for the simplest instrument that gives the direction and the altitude of a known body. One sighting of Earth gives both. The centre of Earth can be found at almost any phase (Pu et al., 2018), also near full Earth, where the rotation fails: in the 44 simulated cases with more than 95% of the disk lit its error stayed below 0.03°. It takes a camera that can be pointed at Earth and a tilt sensor, and the camera may already be on board. What it requires is calibration, which a movable camera mast makes harder unless the tilt sensor sits beside the camera. An error of 0.1° between camera and tilt sensor moves the band by 3 km, as much as its half-width, and the alignment may have to be calibrated again on the Moon (McKee, 2025). A star camera with an equally good tilt sensor saves another 1 km or so, and it works from anywhere on the Moon. The Sun closes most of that gap by day. Yang et al. (2014) consider the combination of the Sun and Earth of little practical value because both are seen together only for a short time; near the centre of the near side Earth is more than half lit throughout the lunar night, when the Sun is absent.

A rover that carries a camera could also locate itself without driving, from a panorama of the horizon (Cozman et al., 2000). The profile has its place where the horizon is dark or without features, and on any drive that is made for other reasons, since it needs no images of the terrain apart from those that measure the distance.

The results on the rotation remain useful where an attitude or a wide search is at stake. The satellite images support the synthetic ones in the median and show them to be pessimistic near full Earth. They cannot settle the rate of gross errors, for which 59 images are too few. The satellites also differ from the Moon as a viewpoint. They stay above the equator, they are nine times closer, and only one band in the blue was used. A thin crescent brings a further difficulty that was not modelled: when 3% of the disk is lit, the Sun stands only about 20° from Earth and its stray light may reach the camera. Images of Earth taken from a distant spacecraft with known orientation would be a more direct test.

The map deserves as much attention as the instruments. A local fault caused all failures on highlands, and in the simulated mare a doubled map error did more harm than any doubled vehicle error. Regions where SLDEM2015 is weak could be marked beforehand, for instance by comparing it with the laser tracks tile by tile. On maria a finer map would probably help more than a better view of the sky. A second drive in another direction would be a further safeguard.

The vehicle in this study is simulated, and its errors are assumptions. The slope was taken as the mean over 62.5 m, which a real rover would have to build up from many readings of its pitch while its wheels sink, slip and climb over stones. On highlands heading and tilt can be several times worse than assumed without much harm after 5 km. On maria they cannot: a slope error of 0.3° that persists over 500 m already removes a third of the correct positions, and no published value was found with which the assumption could be compared. The distance must be measured with images or by other means of similar accuracy. Visual odometry has reached 1-4% in ground tests for Yutu (Wan et al., 2014) and about 2% in tests of the Mars rover software (Maimone et al., 2007), while dead reckoning with wheels and an inertial unit can be wrong by 15% (Wan et al., 2014). Detours around obstacles smaller than 62.5 m were not modelled, nor were the lens errors and the stray light of a real camera. The sites lie in two tiles of the eastern near side, so the lengths given here should not be carried over to other terrain without a look at its relief.

The geometry sets where Earth can be used. The far side is excluded, and near the poles Earth stands low and is often hidden by terrain. The width of the band does not depend on the place, but near the sub-Earth point the azimuth of Earth is lost as a reference for the heading; a tilt error then turns into a larger error of the azimuth, and places within 3° of that point were not tested.

## 5. Conclusions

In these simulations a rover that had lost its position on the near side of the Moon recovered it from the elevation profile of its own drive, and the sky had to contribute little beyond a direction and an altitude. Both come from a sighting of Earth and a tilt sensor good to 0.05°, repeated on long drives. Losing the direction lengthens the drive needed for a reliable match by 1.0-2.8 km. The altitude shortens it by 1.4 km compared with a search of 300 km by 300 km, and beyond that the drive grows by only 0.7-0.8 km for each tenfold increase in the area to be searched. The rotation of the lit disk can be measured to about half a degree through real clouds when 3-95% of the disk is lit. It adds 0.2 km when it limits the area and 0.4 km when it is used as a probability. These lengths hold when the area contains the rover.

With errors from satellite images and terrain from NAC models, the altitude raised the share of positions found after 2 km from 49% to 81% on highlands and from 8% to 24% on maria, and the rotation, as a probability, to 89% and 35%. A drive of 5 km was enough on highlands, whereas maria took 10 km or more. The relief of the ground in units of the map error tells beforehand which of the two to expect. The method depends on elevation models that agree with the ground and, on maria, on a good measurement of slope and distance. The step that is missing is a real drive, first on Earth and then on the Moon.

# Appendix A. Search procedure

The map is smoothed with a Gaussian of 40 m and read by bilinear interpolation. The track is laid out from each candidate starting point with the azimuth of Earth at that point, including the curvature of the Moon to second order. For each candidate the offset is removed from the differences between map and profile, and a linear trend is removed in part, in proportion to the expected tilt error. The local minima of the sum of squares in windows of 5 by 5 candidates are ranked, and the best 100 are kept for each drive length. Equation (2) is then minimised from each of them by 20 damped Gauss-Newton steps with numerical derivatives. The offset has no prior, and $\sigma_b$ is the constant tilt error in radians, so $b(s - \bar{s})$ is a height. The position is not bound to the area during this refinement, so a rover just outside the area can still be found. In the simulated drives the true place fitted better than the chosen one, but had been lost in the coarse search, in at most 2.5% of the cases for any area and length.

Two steps are combined as follows. Let $J_1$ and $J_2$ be the lowest costs in the first area $A_1$, band or strip, and in the square $A_2$, $n$ the number of points compared and $p = 0.95$ the probability that the strip contains the rover. The same $p$ was used for the band; with 0.975 instead, 4 of the 4,360 results would change between correct and wrong. The square is searched only if $J_1/n$ exceeds a limit that 95% of the true positions met in 60 development drives in each terrain: 1.03, 1.04, 1.05, 1.14 and 1.20 for drives of 1, 2, 5, 10 and 20 km. Its best place is then chosen if

$$n \ln \frac{J_1}{J_2} > 2 \ln \left( \frac{p / A_1}{(1 - p) / A_2} \right) . \tag{A.1}$$

The rule is a heuristic with the form of a likelihood ratio. The right-hand side compares the prior probabilities per unit area; strictly $A_2$ should exclude $A_1$, which changes it by no more than 0.07. The left-hand side is twice the log-likelihood ratio of two sums of squares when the size of the errors is not known to the rover. It is not exact here because $J$ also contains the prior terms of Eq. (2). No such rule is needed when the observations are used as probabilities, since $-2 \ln$ of their density is added to $J$ and the lowest sum is taken. The limit rises with the length because the errors of the summed slopes grow along the track, which Eq. (2) does not model.

# Appendix B. Test sites

**Table B.1.** The 32 test sites. The last three columns give the correct positions of 30 drives when the strip is searched first and then the square.

| No. | Site | NAC model | Terrain | Latitude | Longitude | Relief (m) | Map difference (m) | 2 km | 5 km | 10 km |
|---|---|---|---|---|---|---|---|---|---|---|
| 1 | Apollo 11 | APOLLO11 | mare | 0.8° N | 23.4° E | 3 | 2.5 | 5 | 16 | 30 |
| 2 | Apollo 15 | APOLLO15_2 | mare | 26.0° N | 3.6° E | 7 | 1.9 | 17 | 23 | 28 |
| 3 | Arago | ARAGO2_1 | mare | 7.9° N | 21.0° E | 5 | 2.6 | 5 | 23 | 30 |
| 4 | Carrel | CARRELIMP01 | mare | 9.1° N | 25.5° E | 5 | 2.9 | 6 | 21 | 30 |
| 5 | Cauchy | CAUCHY | mare | 8.0° N | 37.6° E | 4 | 3.5 | 4 | 10 | 14 |
| 6 | Dorsa Aldrovandi | ALDROVANDI2 | mare | 23.4° N | 28.7° E | 14 | 2.9 | 11 | 24 | 28 |
| 7 | Dorsum Nicol | DORSUMNICOL | mare | 18.2° N | 22.8° E | 9 | 2.8 | 10 | 25 | 30 |
| 8 | Gardner | GARDNER01 | mare | 17.7° N | 33.9° E | 22 | 3.4 | 19 | 30 | 30 |
| 9 | Isis and Osiris | ISISOSIRIS | mare | 18.8° N | 27.5° E | 6 | 3.2 | 6 | 23 | 30 |
| 10 | Jansen U | JANSENU01 | mare | 11.7° N | 32.6° E | 5 | 2.9 | 5 | 19 | 27 |
| 11 | Lamont | LAMONTIMP1 | mare | 4.6° N | 22.9° E | 7 | 2.5 | 11 | 28 | 30 |
| 12 | Linné | LINNECRATER | mare | 27.7° N | 11.8° E | 3 | 2.7 | 7 | 19 | 26 |
| 13 | Lunokhod 2 | LUNOKHOD2 | mare | 25.8° N | 30.7° E | 4 | 3.0 | 3 | 5 | 10 |
| 14 | Manilius | MANILUS | mare | 14.9° N | 6.5° E | 8 | 3.0 | 5 | 26 | 28 |
| 15 | Maskelyne | MASKELYNE | mare | 4.2° N | 33.7° E | 6 | 3.7 | 4 | 22 | 28 |
| 16 | Menelaus | MENELAUS | mare | 14.0° N | 15.3° E | 13 | 2.4 | 17 | 30 | 30 |
| 17 | Mons Esam | MONSESAM | mare | 14.5° N | 35.8° E | 5 | 2.7 | 7 | 22 | 30 |
| 18 | Mount Marilyn | MTMARILYN | mare | 1.2° N | 39.8° E | 13 | 2.9 | 13 | 28 | 30 |
| 19 | Rosse | ROSSECRTR | mare | 17.9° S | 35.0° E | 10 | 2.5 | 16 | 28 | 30 |
| 20 | SW Fecunditatis | SWFECUNPIT1 | mare | 6.7° S | 42.9° E | 14 | 2.9 | 12 | 28 | 30 |
| 21 | Serenitatis ridge | SERENRIDGE1 | mare | 23.8° N | 24.6° E | 6 | 2.6 | 8 | 15 | 27 |
| 22 | Serenitatis rille | RILLERDGE | mare | 28.5° N | 28.1° E | 4 | 3.2 | 1 | 6 | 8 |
| 23 | Sinas | SNASCONE01 | mare | 9.5° N | 31.6° E | 7 | 2.7 | 9 | 25 | 29 |
| 24 | Sosigenes | SOSIGENES01 | mare | 8.3° N | 18.9° E | 6 | 3.1 | 7 | 23 | 29 |
| 25 | Apollo 16 | APOLLO16 | highland | 9.1° S | 15.5° E | 25 | 2.5 | 26 | 30 | 30 |
| 26 | Dolland B | DOLLANDB | highland | 10.6° S | 16.0° E | 36 | 2.1 | 29 | 30 | 30 |
| 27 | Fresh crater 18 | FRSHCRATER18 | highland | 27.1° S | 3.1° E | 29 | 2.3 | 26 | 30 | 30 |
| 28 | Nectaris rim I | NECTRIMI | highland | 17.1° S | 26.6° E | 27 | 5.5 | 17 | 22 | 28 |
| 29 | Nectaris rim II | NECTRIMII | highland | 12.1° S | 41.7° E | 32 | 2.6 | 25 | 30 | 30 |
| 30 | Polybius K | POLYBIUSK01 | highland | 23.8° S | 24.4° E | 34 | 2.6 | 25 | 30 | 30 |
| 31 | Theophilus | THEOPHILUS | highland | 13.3° S | 25.3° E | 32 | 2.3 | 27 | 30 | 30 |
| 32 | Theophilus 1 | THEOPHILUS1 | highland | 11.5° S | 24.6° E | 37 | 3.2 | 25 | 30 | 30 |

The relief is the standard deviation of the map elevation along 5 km after removal of a straight line, the map difference that between NAC model and SLDEM2015 along the drives; both are medians.

# CRediT authorship contribution statement

**Ahmet Ertuğrul Arık:** Conceptualization, Methodology, Software, Validation, Formal analysis, Investigation, Data curation, Visualization, Writing - original draft, Writing - review & editing.

# Declaration of competing interest

The author declares that there are no known competing financial interests or personal relationships that could have appeared to influence the work reported in this paper.

# Funding

This research did not receive any specific grant from funding agencies in the public, commercial, or not-for-profit sectors.

# Data availability

All input data are public: SLDEM2015 (https://imbrium.mit.edu/DATA/SLDEM2015/), the NAC terrain models (https://pds.lroc.im-ldi.com/data/LRO-L-LROC-5-RDR-V1.0/LROLRC_2001/; products listed in Table B.1), the gravity model (https://pds-geosciences.wustl.edu/grail/grail-l-lgrs-5-rdr-v1/) and the images of GOES-16, GOES-17 and Himawari-8 in the archives of the NOAA Open Data Dissemination programme (https://registry.opendata.aws/noaa-goes/, https://registry.opendata.aws/noaa-himawari/). The scripts and result tables of this study are archived at Zenodo (Arık, 2026), https://doi.org/10.5281/zenodo.25784707, and available at https://github.com/elestirmen/lunar-rover-profile.

# Declaration of generative AI and AI-assisted technologies in the manuscript preparation process

During the preparation of this work the author used Claude Opus 5.6 (Anthropic) to assist with coding, data analysis, literature search and writing. The author reviewed and edited the content as needed and takes full responsibility for the content of the published article.